\documentclass{article}

\usepackage[preprint]{neurips_2026}

\usepackage[utf8]{inputenc}
\usepackage[T1]{fontenc}
\usepackage{hyperref}
\usepackage{url}
\usepackage{booktabs}
\usepackage{amsmath,amssymb,amsthm}
\usepackage{nicefrac}
\usepackage{microtype}
\usepackage{xcolor}
\usepackage{graphicx}
\usepackage{algorithm}
\usepackage[noend]{algpseudocode}
\usepackage[capitalise,noabbrev]{cleveref}

\newtheorem{lemma}{Lemma}[section]
\newtheorem{proposition}[lemma]{Proposition}
\newtheorem{corollary}[lemma]{Corollary}
\theoremstyle{definition}
\newtheorem*{modelG}{Model G}
\theoremstyle{remark}
\newtheorem{remark}[lemma]{Remark}

\DeclareMathOperator{\Var}{Var}
\DeclareMathOperator{\Cov}{Cov}
\DeclareMathOperator{\diag}{diag}
\newcommand{\E}{\mathbb{E}}
\newcommand{\Normal}{\mathcal{N}}

\newcommand{\xhat}{\hat{x}}

\newcommand{\ats}{\alpha_{t|s,i}}          
\newcommand{\sts}{\sigma^2_{t|s,i}}        
\newcommand{\cz}{c_{u,i}}                  
\newcommand{\cx}{c_i}                      
\newcommand{\vpost}{\sigma^2_{t\to s,i}}   
\newcommand{\Vstar}{V^{\star}}             

\colorlet{termshade}{black!12}

\title{A Closed-Form Per-Frequency Variance Term for the Ancestral Sampler of Blurring Diffusion}

\author{%
  Mario Pascual-Gonz\'alez$^{1,2}$ \quad
  Sa\'ul De los Reyes-P\'erez-Cejuela$^{2}$ \\[0.35em]
  \textbf{Ariadna Jim\'enez-Partinen}$^{1,3,4}$ \quad
  \textbf{Rafael Marcos Luque-Baena}$^{1,3,4}$\thanks{Corresponding author: \texttt{rmluque@uma.es}} \\[0.35em]
  \textbf{Ezequiel L\'opez-Rubio}$^{1,3,4}$ \\[0.85em]
  \normalfont
  $^{1}$Department of Computer Languages and Computer Science, University of M\'alaga, Spain \\
  $^{2}$Department of Computer Science, Universidad Aut\'onoma de Madrid, Spain \\
  $^{3}$IBIMA Plataforma BIONAND, M\'alaga, Spain \\
  $^{4}$ITIS Software, University of M\'alaga, Spain
}
\begin{document}

\maketitle

\begin{abstract}
The ancestral sampler of a diffusion model draws each reverse step from the posterior of the forward process, with the network's estimate in the place of the clean image.
Even with the exact denoiser, this step has the right mean and too little variance.
By the law of total variance it drops the uncertainty that remains about the clean image, and the loss adds up when the steps are few.
Existing corrections obtain that uncertainty from the network with extra training or extra evaluations.
They do not cover blurring diffusion, whose forward process treats each frequency differently.
We show that for blurring diffusion the dropped variance has a closed form per frequency when the data are modelled as independent Gaussian frequencies with the measured spectrum.
Adding this term makes every step draw from the exact reverse transition of that model with the exact denoiser.
A chain that starts from the forward marginal then keeps it for any number of steps and any time grid.
The term costs no extra network evaluation, no training and no tuned parameter.
For any data, the term is an upper bound of the average dropped variance of each frequency.

\end{abstract}

\begin{figure}[!h]
  \centering
  \includegraphics[width=\linewidth]{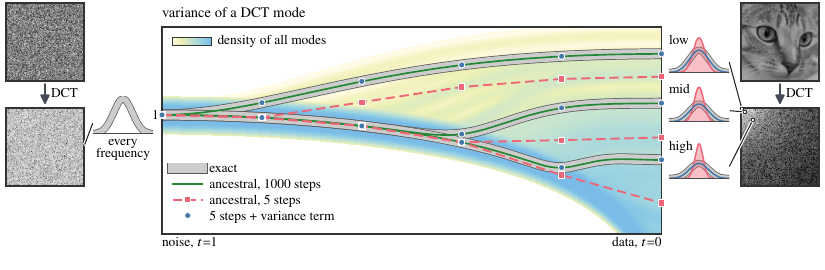}
  \caption{Variance of three DCT modes (low, mid, high frequency) along the sampler, from noise ($t=1$, left) to data ($t=0$, right), on a logarithmic axis; at both ends, the image, its DCT and the Gaussian of each mode.
  Computed from the Gaussian model with the exact denoiser, not from a trained network: modes $\Normal(0,P_i)$, with $P_i$ the radial average of the squared DCT coefficients of the image on the right (scikit-image, CC0).
  Shading: density of the exact variance over all modes.
  With 5 steps the ancestral sampler ends short of $P_i$ in every mode; the variance term ends on target.}
  \label{fig:overview}
\end{figure}

\section{Introduction}
\label{sec:introduction}

A diffusion model generates an image by reversing, step by step, a process that turns images into noise \citep{ho2020denoising}.
Each step costs one evaluation of a network, so samplers that need few steps are sought.
The ancestral sampler draws each step from the posterior of the forward process, with the network's estimate in the place of the unknown clean image.
Given a noisy state, many clean images are possible, and the step replaces them by their mean.
This keeps the mean of the reverse transition and drops part of its variance.
With many small steps the dropped part is negligible.
With few large steps it adds up.
For independent Gaussian frequencies and the exact denoiser, every frequency of the samples ends with less variance than the data (\cref{cor:deficit}).

The remedy is known in form.
\citet{bao2022analytic} show that the optimal isotropic variance of a reverse step is the variance of the forward posterior plus a squared coefficient times the average uncertainty about the clean image.
The difficulty is that uncertainty, which existing methods obtain from the network.
They estimate one scalar per step by Monte Carlo \citep{bao2022analytic}, train additional networks \citep{bao2022estimating,ou2024diffusion,xia2026improved}, or use the Jacobian of the network at each step \citep{schioppa2026covariance,akhtar2026value}.
All of them address standard diffusion, whose forward process treats every frequency alike.
None of them gives the uncertainty in closed form from statistics of the data.
None covers a forward process that depends on the frequency.
Blurring diffusion \citep{hoogeboom2023blurring} is such a process.
It blurs the image while it adds noise, so each frequency has its own signal-to-noise schedule.
Its sampler already works frequency by frequency.

This note shows that for blurring diffusion the dropped variance has a closed form per frequency when the frequencies of the data are modelled as independent Gaussians whose variances are the spectrum measured on the training set (\cref{fig:overview}).
One step from pure noise shows the idea.
The ancestral sampler returns the mean image plus noise and loses exactly the variance between images, and the variance term gives it back.

Our contributions are three.
(i)~We identify the variance that the ancestral step of blurring diffusion drops in each frequency, for any data (\cref{lem:dropped}), and give its closed form from the spectrum of the data (\cref{lem:closed}).
The sampler that adds it (\cref{alg:sampler}) needs no extra network evaluation, no training and no tuned parameter.
(ii)~We prove that, for independent Gaussian frequencies and the exact denoiser, every step of this sampler is the exact reverse transition.
A chain that starts from the forward marginal then keeps it for any number of steps and any time grid (\cref{prop:exact}).
We also give the variance deficit of the uncorrected sampler as an explicit sum (\cref{cor:deficit}).
(iii)~We state the boundary of the result for data whose frequencies are correlated or not Gaussian (\cref{prop:boundary}).

\section{Background}
\label{sec:background}

\paragraph{Modes and the forward process.}
We describe an image of $S\times S$ pixels by the $d=S^2$ coefficients of its orthonormal two-dimensional discrete cosine transform (DCT).
We call each coefficient a \emph{mode} and index it by $i$; a mode is one spatial frequency.
Then $x_i$ is mode $i$ of a clean image, and $x$ is all its modes.
Blurring diffusion \citep{hoogeboom2023blurring} destroys an image by blurring it and adding noise at the same time.
In the DCT basis, both operations act on each mode separately.
At a time $t\in[0,1]$, mode $i$ of the noisy state is
\begin{equation}
  u_{t,i} = \alpha_{t,i}\,x_i + \sigma_t\,\varepsilon_i,
  \qquad \varepsilon_i\sim\Normal(0,1)\ \text{independent},
  \label{eq:forward}
\end{equation}
where $\alpha_{t,i}>0$ is the share of mode $i$ that survives at time $t$ and $\sigma_t>0$ is the noise level, the same for every mode \citep[Eq.~19]{hoogeboom2023blurring}.
The signal scale $\alpha_{t,i}$ is the product of a scalar noise schedule $a_t$, with $a_t^2+\sigma_t^2=1$, and of a blur factor in $(0,1]$ that damps a mode more as $t$ grows and as its frequency grows.
Without blur that factor is one, and \cref{eq:forward} is standard diffusion.
Our statements use that the process acts on each mode separately, that $0<\alpha_{t,i}\le1$ and $\sigma_t>0$, and that, for every mode, the signal-to-noise ratio $\alpha_{t,i}^2/\sigma_t^2$ decreases strictly with $t$.
At $t=1$ the state is almost pure noise: in the schedule of \citet{hoogeboom2023blurring}, $\alpha_{1,i}^2\le a_1^2\approx 4.5\times10^{-5}$.
At $t=0$ it is the image plus noise of variance $\sigma_0^2\approx4.5\times10^{-5}$.

\paragraph{One step.}
For two times $s<t$, the forward process takes mode $i$ from $s$ to $t$ by multiplying it by $\ats=\alpha_{t,i}/\alpha_{s,i}$ and adding Gaussian noise of variance $\sts=\sigma_t^2-\ats^2\,\sigma_s^2$.
We measure the size of the step by its \emph{step fraction}
\begin{equation}
  \gamma_i \;=\; \frac{\sts}{\sigma_t^2}
  \;=\; 1-\frac{\alpha_{t,i}^2/\sigma_t^2}{\alpha_{s,i}^2/\sigma_s^2} \;\in\;(0,1),
  \label{eq:gamma}
\end{equation}
the fraction of the noise present at time $t$ that the forward process adds between $s$ and $t$: close to zero for a small step, close to one for a step that starts from pure noise.
If the clean image were known, the state at $s$ given the state at $t$ would follow a Gaussian, the \emph{forward posterior}, independently for each mode \citep[Eqs.~17 and~18, written here with the step fraction]{hoogeboom2023blurring}:
\begin{equation}
  u_{s,i}\mid u_t,x \;\sim\; \Normal\bigl(\cz\,u_{t,i}+\cx\,x_i,\;\vpost\bigr),
  \quad
  \cz=\ats\,\frac{\sigma_s^2}{\sigma_t^2},\quad
  \cx=\alpha_{s,i}\,\gamma_i,\quad
  \vpost=\sigma_s^2\,\gamma_i .
  \label{eq:posterior}
\end{equation}

\paragraph{The ancestral sampler.}
The sampler of blurring diffusion \citep[Algorithm~1]{hoogeboom2023blurring} is the sampler of \citet{ho2020denoising} with the variance of the forward posterior, applied per mode; we call it the \emph{ancestral sampler}.
It walks down a grid of times $1=t_0>t_1>\dots>t_N=0$.
At each step from $t=t_j$ to $s=t_{j+1}$, one network evaluation gives an estimate $\xhat$ of the clean image from the state.
The sampler then draws from \cref{eq:posterior} with $\xhat$ in the place of $x$:
\begin{equation}
  u_{s,i} = \cz\,u_{t,i}+\cx\,\xhat_i+\sigma_{t\to s,i}\,\xi_i,
  \qquad \xi_i\sim\Normal(0,1).
  \label{eq:ancestral}
\end{equation}
The \emph{exact denoiser} is the conditional mean $\xhat=\E[x\mid u_t]$, the minimiser of the training loss.

\section{The variance that the ancestral step drops}
\label{sec:problem}

The ancestral step replaces the unknown clean image by one estimate.
We compare it with the \emph{reverse transition} $q(u_s\mid u_t)$, the distribution of the state at $s$ given the state at $t$ under the forward process.
An exact sampler would draw from it.
The following lemma gives its first two moments for any data.

\begin{lemma}[The dropped variance]
\label{lem:dropped}
Let the clean image $x$ have any distribution with finite second moments, and let $0\le s<t\le 1$.
For all modes $i\neq i'$, the reverse transition $q(u_s\mid u_t)$ of the forward process of \cref{eq:forward} satisfies
\begin{align}
  \E[u_{s,i}\mid u_t] &= \cz\,u_{t,i}+\cx\,\E[x_i\mid u_t], \label{eq:rev-mean}\\
  \Var(u_{s,i}\mid u_t) &= \vpost+\cx^2\,\Var(x_i\mid u_t),
  \qquad
  \Cov(u_{s,i},u_{s,i'}\mid u_t) = \cx\,c_{i'}\,\Cov(x_i,x_{i'}\mid u_t). \label{eq:rev-var}
\end{align}
\end{lemma}

\begin{proof}
By \cref{eq:posterior}, given $u_t$ and $x$ we can write $u_{s,i}=\cz\,u_{t,i}+\cx\,x_i+\sigma_{t\to s,i}\,\xi_i$, where the $\xi_i\sim\Normal(0,1)$ are independent of one another and of $(u_t,x)$.
Taking the expectation given $u_t$ gives \cref{eq:rev-mean}.
The law of total covariance, conditioning on $x$ as well, gives \cref{eq:rev-var}: given $u_t$, the conditional means $\cz\,u_{t,i}+\cx\,x_i$ have covariance $\cx\,c_{i'}\Cov(x_i,x_{i'}\mid u_t)$, and the noise adds $\vpost$ on the diagonal only.
\end{proof}

With the exact denoiser, the ancestral step has the mean of the reverse transition, and its variance $\vpost$ is only the first term of \cref{eq:rev-var}.
The step drops $\cx^2\Var(x_i\mid u_t)$: the uncertainty that remains about the clean image once the noisy state is seen, times the squared weight of the clean image in the step.

\paragraph{Running example: one step from pure noise.}
Write $m_i=\E[x_i]$ and $P_i=\Var(x_i)$ for the mean and the variance of mode $i$ over the data.
Take one sampled step from $t=1$ to a time $s<1$, in the limit $\alpha_{1,i}=0$ of a state of pure noise.
In that limit \cref{eq:posterior} holds with a step fraction of one, so $\cz=0$, $\cx=\alpha_{s,i}$ and $\vpost=\sigma_s^2$.
The state carries no information about the image, so the exact denoiser returns the mean of the data, $\xhat_i=m_i$, the same for every sample.
The ancestral step then returns $u_{s,i}=\alpha_{s,i}\,m_i+\sigma_s\,\xi_i$: the mean image plus noise, with variance $\sigma_s^2$.
The forward marginal at time $s$ has variance $\alpha_{s,i}^2P_i+\sigma_s^2$.
The step has lost $\alpha_{s,i}^2P_i$, all of the variance between images.
This is the dropped term of \cref{eq:rev-var}, because $\Var(x_i\mid u_1)=P_i$.

\section{A closed-form variance term}
\label{sec:method}

\Cref{lem:dropped} names the remedy: add the dropped variance back.
The obstacle is $\Var(x_i\mid u_t)$, which is not known for real data.
We give a model under which it has a closed form with one measured input.

\begin{modelG}[Gaussian model with independent modes]
The modes of the clean image are independent, and $x_i\sim\Normal(m_i,P_i)$, where $m_i$ and $P_i>0$ are the mean and the variance of mode $i$ over the training images.
\end{modelG}

We call $(P_i)$ the \emph{spectrum} of the data; it is computed once from the training set.
Model~G keeps the first two moments of every mode and discards the dependence between modes and the shape of their distributions (\cref{prop:boundary}).

\begin{lemma}[Closed form]
\label{lem:closed}
Under Model~G, for every $t\in[0,1]$, the modes of $x$ given $u_t$ are independent, and $x_i\mid u_t\sim\Normal(\xhat_i,W_i(t))$ with
\begin{equation}
  \xhat_i = m_i+\frac{\alpha_{t,i}\,P_i}{\alpha_{t,i}^2P_i+\sigma_t^2}\,\bigl(u_{t,i}-\alpha_{t,i}\,m_i\bigr),
  \qquad
  W_i(t) = \frac{P_i\,\sigma_t^2}{\alpha_{t,i}^2P_i+\sigma_t^2}.
  \label{eq:W}
\end{equation}
The variance $W_i(t)$ does not depend on the state $u_t$, satisfies $0<W_i(t)\le P_i$, and increases with $t$.
\end{lemma}

The proof is Gaussian conditioning of $x_i$ on $u_{t,i}$ (\cref{app:proofs}).
What remains uncertain about a mode is a fixed function of time and of the variance of that mode in the data.
It never exceeds $P_i$, so its value needs no clipping.
An estimate obtained from a network does need clipping \citep{bao2022analytic}.
In the running example, $W_i(1)=P_i$ and $\cx^2\,W_i(1)=\alpha_{s,i}^2P_i$: exactly the variance that the ancestral step lost.

The \emph{corrected step} is the ancestral step of \cref{eq:ancestral} with its variance enlarged by the \emph{variance term} $\cx^2\,W_i(t)$:
\begin{equation}
  u_{s,i} = \cz\,u_{t,i}+\cx\,\xhat_i+\sqrt{\vpost+\cx^2\,W_i(t)}\;\xi_i,
  \qquad \xi_i\sim\Normal(0,1).
  \label{eq:corrected}
\end{equation}
\Cref{alg:sampler} gives the whole sampler.
It differs from the ancestral sampler only in the variance of the step.
Nothing is trained or tuned; the only input is the spectrum, $d$ numbers computed once.

\begin{algorithm}[t]
\caption{Ancestral sampler of blurring diffusion \citep[Algorithm~1]{hoogeboom2023blurring} with the variance term (shaded). Operations are elementwise in the modes.}
\label{alg:sampler}
\begin{algorithmic}[1]
\Require noise-prediction network $\hat\varepsilon_\theta$; schedule $\alpha_{t,i}$, $\sigma_t$; spectrum $(P_i)$; grid $1=t_0>\dots>t_N=0$
\State $z\sim\Normal(0,I)$ \Comment{pixels}
\For{$j=0,\dots,N-1$}
  \State $t\gets t_j$,\; $s\gets t_{j+1}$;\quad $u_t\gets\mathrm{DCT}(z)$;\quad $\xhat\gets\bigl(u_t-\sigma_t\,\mathrm{DCT}(\hat\varepsilon_\theta(z,t))\bigr)/\alpha_t$ \Comment{one network evaluation}
  \State $v_i\gets\vpost+\colorbox{termshade}{$\cx^2\,P_i\,\sigma_t^2/(\alpha_{t,i}^2P_i+\sigma_t^2)$}$ \Comment{variance of the step, with our term, \cref{eq:W}}
  \State $u_s\gets\cz\,u_t+\cx\,\xhat+\sqrt{v}\,\xi$ with $\xi\sim\Normal(0,I)$ \Comment{per mode; coefficients of \cref{eq:posterior}}
  \State $z\gets\mathrm{IDCT}(u_s)$
\EndFor
\State \Return $z$
\end{algorithmic}
\end{algorithm}

The sampler of blurring diffusion already draws its noise in the DCT basis with a variance $\vpost$ that depends on the mode, so a variance term per mode needs no new transform.
A variance term per mode is also what the process requires.
A scalar is exact under Model~G only when $\cx^2\,W_i(t)$ is the same for all modes, and under blur $\cx$ and $\alpha_{t,i}$ differ from mode to mode even for a flat spectrum.

\begin{proposition}[Exactness under the model]
\label{prop:exact}
Assume Model~G and the exact denoiser $\xhat=\E[x\mid u_t]$.
Then, for all $0\le s<t\le1$, the corrected step of \cref{eq:corrected} draws $u_s$ from the reverse transition $q(u_s\mid u_t)$.
Consequently, on any grid $1\ge t_0>t_1>\dots>t_N\ge0$ and for any number of steps $N\ge1$: if $u_{t_0}$ is drawn from the forward marginal $q_{t_0}$ and every step is \cref{eq:corrected}, then $u_{t_j}$ has the forward marginal $q_{t_j}$ for every $j$, that is, independent modes with $u_{t_j,i}\sim\Normal\bigl(\alpha_{t_j,i}\,m_i,\;\alpha_{t_j,i}^2P_i+\sigma_{t_j}^2\bigr)$.
\end{proposition}

\begin{proof}
Under Model~G the vector $(x,u_s,u_t)$ is jointly Gaussian, so $q(u_s\mid u_t)$ is Gaussian and is determined by its mean and its covariance.
By \cref{lem:dropped,lem:closed}, its mean is $\cz\,u_{t,i}+\cx\,\xhat_i$ and its covariance is diagonal with entries $\vpost+\cx^2\,W_i(t)$: this is the distribution of \cref{eq:corrected}.
For the chain we use induction: if $u_t\sim q_t$ and $u_s$ is drawn from $q(u_s\mid u_t)$, the pair $(u_t,u_s)$ has the joint distribution of the forward process at the two times, so $u_s\sim q_s$.
\end{proof}

Under Model~G the variance term is not an approximation of the missing variance.
It is the missing variance.
The corrected sampler is then exact with one step or with a thousand, on a uniform grid or on any other.
\Cref{alg:sampler} departs from the conditions of \cref{prop:exact} only in its start.
It draws from $\Normal(0,I)$, as the ancestral sampler does, whereas $q_1$ has mean $\alpha_{1,i}\,m_i$ and variance $\alpha_{1,i}^2P_i+\sigma_1^2$ in mode $i$.
Its last step must be sampled.
Returning the mean of the last step is a common convention \citep{ho2020denoising} that costs the ancestral sampler only the variance $\sigma^2_{t_{N-1}\to t_N,i}\le\sigma_{t_N}^2$ of that step.
For the corrected sampler it would also remove the last variance term, which is nearly all the variance of the modes whose signal-to-noise ratio is still low at $t_{N-1}$.

\Cref{lem:dropped} concerns one step.
The next corollary shows how the losses of the steps add up along the chain.

\begin{corollary}[Deficit of the ancestral chain]
\label{cor:deficit}
Assume Model~G, the exact denoiser and $u_{t_0}\sim q_{t_0}$.
Run the ancestral sampler of \cref{eq:ancestral} with every step sampled; let $V_{j,i}$ be the variance of mode $i$ of its state at time $t_j$, and $\Vstar_{j,i}=\alpha_{t_j,i}^2P_i+\sigma_{t_j}^2$ that of the forward marginal.
Then the state has the mean of the forward marginal at every $t_j$, and the \emph{deficit} $\delta_{j,i}=\Vstar_{j,i}-V_{j,i}$ satisfies $\delta_{0,i}=0$, $\delta_{j,i}>0$ for every $j\ge1$, and
\begin{equation}
  \delta_{j+1,i} = g_{j,i}^2\,\delta_{j,i}+c_{j,i}^2\,W_i(t_j),
  \qquad\text{hence}\qquad
  \delta_{N,i} = \sum_{j=0}^{N-1}\Bigl(\,\prod_{k=j+1}^{N-1}g_{k,i}^2\Bigr)\,c_{j,i}^2\,W_i(t_j) .
  \label{eq:deficit}
\end{equation}
Here $c_{j,i}$ is the weight $\cx$ of the step from $t_j$ to $t_{j+1}$, and $g_{j,i}$ is the factor by which that step multiplies the state: $g_{j,i}=\cz+\cx\,\alpha_{t,i}P_i/(\alpha_{t,i}^2P_i+\sigma_t^2)$ at $t=t_j$ and $s=t_{j+1}$.
\end{corollary}

The ancestral chain puts the mean of every mode in the right place (proof in \cref{app:proofs}).
It is short of variance in every mode at every grid time after the first step.
Its deficit is the sum of the variances dropped at each step, each multiplied by the squared factors of the later steps.
The variance term removes the summands one by one.
With a single step it is the running example, $\delta_{1,i}=\alpha_{s,i}^2P_i$.

\begin{remark}[Why many steps do not need the term, and few steps do]
\label{rem:many}
By \cref{eq:posterior}, the variance that a step drops is $\alpha_{s,i}^2\,\gamma_i^2\,\Var(x_i\mid u_t)$, of second order in the step fraction, while the variance that it keeps, $\sigma_s^2\,\gamma_i$, is of first order.
Under Model~G their ratio is $\gamma_i/(1-\gamma_i)$ times a factor below one, and the deficit of \cref{eq:deficit} is bounded by a multiple of the largest step fraction of the grid (\cref{app:proofs}).
The ratio vanishes as the grid refines and is unbounded as the step fraction approaches one.
With few steps the dropped variance can exceed the kept one by orders of magnitude, most of all in the last step, where $\sigma_s$ is smallest.
\end{remark}

\paragraph{Outside the model: the boundary of the exactness.}
Real images need not satisfy Model~G: their modes may be dependent and need not be Gaussian.
The next proposition says what the variance term is then, and what would be exact.
Here $A_t$ denotes the diagonal matrix with entries $\alpha_{t,i}$.

\begin{proposition}[Outside Model~G]
\label{prop:boundary}
Let $x$ have any distribution with mean $m$ and covariance matrix $\Sigma$ in the DCT basis, and let $W_i(t)$ be given by \cref{eq:W} with the spectrum $P_i=\Sigma_{ii}$.
\begin{enumerate}
\item[\textup{(a)}] \emph{Any data.} For every mode and time, $\E\bigl[\Var(x_i\mid u_t)\bigr]\le W_i(t)$, with equality if and only if the exact denoiser of mode $i$ is the affine function of $u_{t,i}$ in \cref{eq:W}.
Hence one corrected step from the forward marginal $q_t$, with the exact denoiser, gives mode $i$ the variance of the forward marginal at $s$ plus $\cx^2\bigl(W_i(t)-\E[\Var(x_i\mid u_t)]\bigr)\ge0$.
\item[\textup{(b)}] \emph{Correlated Gaussian data.} If $x\sim\Normal(m,\Sigma)$, the reverse transition is Gaussian with the mean of \cref{eq:rev-mean} and the covariance $\diag(\vpost)+\diag(\cx)\,C_t\,\diag(\cx)$, where $C_t=\Cov(x\mid u_t)=\Sigma-\Sigma A_t(A_t\Sigma A_t+\sigma_t^2I)^{-1}A_t\Sigma$, and the sampler that draws every step from it is exact in the sense of \cref{prop:exact}.
The corrected step of \cref{eq:corrected} replaces $C_t$ by $\diag(W_i(t))$, where $W_i(t)\ge(C_t)_{ii}$, and it adds no covariance between modes.
\item[\textup{(c)}] \emph{Any data, one step from pure noise.} With $\alpha_{1,i}=0$ and the exact denoiser, one corrected step returns independent Gaussian modes with the exact means and variances of $q_s$.
\end{enumerate}
\end{proposition}

The variance term is what the exact correction becomes when only the spectrum of the data is known (proof in \cref{app:proofs}).
It is the uncertainty that the best affine denoiser of a single mode would leave, and no data with that spectrum leave more on average.
Outside Model~G the corrected step is not the reverse transition as soon as the state carries signal.
By~(a), one step from the forward marginal overshoots the variance of a mode unless the exact denoiser is affine in that mode, whereas the ancestral step falls short by $\cx^2\,\E[\Var(x_i\mid u_t)]$.
Over several steps the variance can end above or below its target, because the exact denoiser of correlated data mixes the modes and the term adds no covariance between them (\cref{app:proofs} has an example).
For correlated Gaussian data the matrix term of~(b) is exact.
It needs the $d\times d$ covariance of the data and one matrix square root per step of the grid, where the variance term needs $d$ numbers.

\section{Related work}
\label{sec:related}

\paragraph{The variance of the reverse step.}
\citet{bao2022analytic} derive the optimal scalar variance of a reverse step and estimate it from the trained network by Monte Carlo.
Without blur, the mean over the modes of the variance of our corrected step is that scalar, evaluated under Model~G (\cref{app:proofs}).
Later methods learn a covariance with additional networks \citep{bao2022estimating,ou2024diffusion,xia2026improved}, the last in a DCT basis.
Others estimate it at every step from the Jacobian of the network, per frequency of a local $8\times8$ DCT \citep{schioppa2026covariance} or in full \citep{akhtar2026value}.
They adapt to the state and to the network, which a closed form cannot do.
This costs training or additional network passes, and they are stated for a forward process without blur.

\paragraph{The covariance of the data and Gaussian analyses.}
\citet{rissanen2024free} map a covariance of the data that is diagonal in the DCT basis to the covariance of the denoiser in closed form.
Without blur, and up to its finite starting noise level, their time update gives $W_i(t)$.
They use it to guide deterministic solvers, not as the variance of a sampling step.
For standard diffusion on Gaussian data with the exact denoiser, \citet{pierret2025diffusion} give the exact solution of the backward equation, with its noise covariance in each eigendirection of the data covariance.
Between two times this solution is the reverse transition, so the exactness of \cref{prop:exact} is elementary in that setting.
\citet{benita2025spectral} and \citet{hurault2026geometry} derive the variance of the samples of finite-step samplers and the recursion of its error.
These works keep an isotropic step noise and use the formulas to choose scalars such as the noise schedule and the amount of stochasticity.
We take the complementary route.
We add the dropped variance back in each frequency, for a process that blurs.
This removes the deficit of \cref{cor:deficit} for every schedule under Model~G.

\paragraph{Samplers for diffusion that blurs.}
Blurring diffusion builds on inverse heat dissipation \citep{rissanen2023generative}.
Its ancestral sampler \citep{hoogeboom2023blurring} keeps the variance of the forward posterior.
The deterministic and multistep samplers of \citet{zhang2023gddim} and the sampler of \citet{daras2022soft} for related blur corruptions do not add the dropped variance either.

\section{Scope, limitations and conclusion}
\label{sec:limitations}

This note has three limitations.
First, the exactness is a statement about a model that images need not satisfy; \cref{prop:boundary} states what remains true then.
Second, the denoiser is assumed exact.
A trained network only approximates $\E[x\mid u_t]$.
The optimal covariance of a reverse step then contains the squared error of the mean \citep{bao2022estimating}, which the variance term does not include.
The statements say nothing about how the added variance interacts with the errors of a network.
Third, the spectrum is taken as known, and its sampling error is not analysed.

Under a Gaussian model of the measured spectrum, the variance that the ancestral sampler of blurring diffusion drops has a closed form per frequency.
Adding it makes every step the exact reverse transition with the exact denoiser.
This holds for any number of steps and any time grid, and it needs no extra network evaluation.
What the variance term changes with a trained network and real images is an empirical question that this note leaves open.\label{endmain}

\bibliographystyle{plainnat}
\bibliography{references}

\appendix
\section{Proofs}
\label{app:proofs}

\paragraph{Proof of \cref{lem:closed}.}
The pairs $(x_i,u_{t,i})$ are independent across modes, so conditioning on $u_t$ is conditioning on $u_{t,i}$.
Each pair is jointly Gaussian with $\Var(u_{t,i})=\alpha_{t,i}^2P_i+\sigma_t^2$ and $\Cov(x_i,u_{t,i})=\alpha_{t,i}P_i$, and Gaussian conditioning gives \cref{eq:W}.
The form $1/W_i(t)=1/P_i+\alpha_{t,i}^2/\sigma_t^2$ shows the bounds, and the monotonicity because the signal-to-noise ratio decreases with $t$.
\qed

\paragraph{Proof of \cref{cor:deficit}.}
By \cref{eq:W}, $\xhat_i$ is an affine function of $u_{t,i}$.
Both \cref{eq:ancestral} and \cref{eq:corrected} therefore have the form $u_{s,i}=g\,u_{t,i}+{}$constant${}+{}$independent noise, with the same factor $g$ and the same constant, and they differ only in the variance of the noise.
The means of the two chains follow the same recursion, and the corrected chain has the forward mean by \cref{prop:exact}.
For the variances, the ancestral chain has $V_{j+1,i}=g_{j,i}^2\,V_{j,i}+\sigma^2_{t_j\to t_{j+1},i}$, and the corrected chain, which is exact, has $\Vstar_{j+1,i}=g_{j,i}^2\,\Vstar_{j,i}+\sigma^2_{t_j\to t_{j+1},i}+c_{j,i}^2\,W_i(t_j)$.
Subtracting gives the recursion, and unrolling it from $\delta_{0,i}=0$ gives the sum.
Every summand is non-negative, and the last one, $c_{N-1,i}^2\,W_i(t_{N-1})$, is positive.
\qed

\paragraph{The ratio and the bound of \cref{rem:many}.}
Under Model~G the dropped and the kept variance of a step are $\cx^2\,W_i(t)$ and $\vpost$, and their ratio is $\gamma_i\,(\alpha_{s,i}^2/\sigma_s^2)\,W_i(t)$.
By \cref{eq:gamma}, $\alpha_{s,i}^2/\sigma_s^2=(\alpha_{t,i}^2/\sigma_t^2)/(1-\gamma_i)$, and by \cref{eq:W}, $(\alpha_{t,i}^2/\sigma_t^2)\,W_i(t)=r/(1+r)$ with $r=\alpha_{t,i}^2P_i/\sigma_t^2$.
The ratio is therefore $\frac{\gamma_i}{1-\gamma_i}\,\frac{r}{1+r}$.
For the bound we use the notation of \cref{cor:deficit}.
Let $\gamma_{j,i}$ be the step fraction of step $j$, and let $\Lambda_i$ be the increase of the logarithm of the signal-to-noise ratio of mode $i$ along the chain, from $t_0$ down to $t_N$, which is finite because $\alpha_{t,i}>0$ and $\sigma_t>0$.
We show that
\begin{equation}
  \sum_{j=0}^{N-1}c_{j,i}^2\,W_i(t_j) \;\le\; P_i\,\Lambda_i\,\max_j\gamma_{j,i}.
  \label{eq:bound}
\end{equation}
By \cref{eq:posterior}, $c_{j,i}=\alpha_{t_{j+1},i}\,\gamma_{j,i}$.
Since $\alpha_{t,i}\le1$ and $W_i(t)\le P_i$ (\cref{lem:closed}), each summand is at most $P_i\,\gamma_{j,i}^2\le P_i\,\gamma_{j,i}\,\max_k\gamma_{k,i}$.
By \cref{eq:gamma}, $-\log(1-\gamma_{j,i})$ is the increase of the logarithm of the signal-to-noise ratio of mode $i$ over step $j$.
These increases add up to $\Lambda_i$, and $\gamma\le-\log(1-\gamma)$ on $(0,1)$, so $\sum_j\gamma_{j,i}\le\Lambda_i$, which gives \cref{eq:bound}.

For the deficit, we bound the products in \cref{eq:deficit}.
The corrected chain is exact (\cref{prop:exact}), and its state at $t_N$ equals $G\,u_{t_{j+1},i}$ plus terms that are independent of $u_{t_{j+1},i}$, with $G=\prod_{k=j+1}^{N-1}g_{k,i}$.
Hence $\Vstar_{N,i}\ge G^2\,\Vstar_{j+1,i}$.
The variance of the forward marginal, $\alpha_{t,i}^2P_i+\sigma_t^2$, is positive at every time; let $\underline V_i$ be its smallest value on $[t_N,t_0]$, which does not depend on the grid.
Then every product in \cref{eq:deficit} is at most $\Vstar_{N,i}/\underline V_i$, and
\[
  \delta_{N,i}\;\le\;\frac{\Vstar_{N,i}}{\underline V_i}\;P_i\,\Lambda_i\,\max_j\gamma_{j,i}.
\]

\paragraph{Proof of \cref{prop:boundary}.}
\emph{(a)}
Let $\ell_i=m_i+w_i\,(u_{t,i}-\alpha_{t,i}\,m_i)$ with $w_i=\alpha_{t,i}P_i/(\alpha_{t,i}^2P_i+\sigma_t^2)$, the affine estimator of \cref{eq:W}.
Its mean squared error uses only the mean and the variance of $x_i$ and the independence of the noise:
\[
  \E\bigl[(x_i-\ell_i)^2\bigr]
  = P_i-2\,w_i\,\alpha_{t,i}\,P_i+w_i^2\,(\alpha_{t,i}^2P_i+\sigma_t^2)
  = W_i(t).
\]
The conditional mean $\E[x_i\mid u_t]$ has the smallest mean squared error among all functions of $u_t$, and that error is $\E[\Var(x_i\mid u_t)]$.
Equality holds if and only if $\E[x_i\mid u_t]=\ell_i$ almost surely.
For the second claim, let $u_t\sim q_t$.
By the law of total variance, the variance of $u_{s,i}$ after a step is the variance of its conditional mean given $u_t$ plus the expectation of its conditional variance.
The corrected step and the reverse transition have the same conditional mean (\cref{eq:rev-mean}), and their conditional variances are $\vpost+\cx^2\,W_i(t)$ and $\vpost+\cx^2\Var(x_i\mid u_t)$ (\cref{eq:rev-var}); the reverse transition returns the forward marginal at $s$.

\emph{(b)}
Gaussian conditioning of $x$ on $u_t=A_t\,x+\sigma_t\,\varepsilon$ gives the covariance $C_t$, which does not depend on $u_t$.
\Cref{lem:dropped} holds for any data and gives the mean and the covariance of the reverse transition, which is Gaussian because $(x,u_s,u_t)$ is.
The induction of \cref{prop:exact} then applies unchanged.
The inequality $W_i(t)\ge(C_t)_{ii}$ is part~(a), because $\Var(x_i\mid u_t)=(C_t)_{ii}$ does not depend on the state.
If $\Sigma$ is diagonal, $C_t$ is diagonal with the entries of \cref{eq:W}, and the two steps coincide.

\emph{(c)}
With $\alpha_{1,i}=0$ the state $u_1$ is independent of $x$, so $\xhat=m$ and $\Var(x_i\mid u_1)=P_i=W_i(1)$.
The step fraction is one, so $\cz=0$, $\cx=\alpha_{s,i}$ and $\vpost=\sigma_s^2$, and \cref{eq:corrected} returns $u_{s,i}=\alpha_{s,i}\,m_i+(\sigma_s^2+\alpha_{s,i}^2P_i)^{1/2}\,\xi_i$ with independent $\xi_i$.
The forward marginal at $s$ has the same means and variances, and in addition the covariance $\alpha_{s,i}\,\alpha_{s,i'}\,\Sigma_{ii'}$ between modes $i\neq i'$.
\qed

\paragraph{An example outside Model~G.}
Take two Gaussian modes with $m=0$, $P_1=P_2=1$ and correlation $\rho$, no blur, and two corrected steps with the exact denoiser: from pure noise to a time $s$ with $\alpha_s^2=\sigma_s^2=1/2$, and from there to clean data ($\alpha=1$ and $\sigma=0$, a limit).
By \cref{prop:boundary}(c) the first step returns independent modes of variance one.
The second step has a step fraction of one, so it returns $\xhat+W^{1/2}\xi$ with $W=1/2$ and $\xhat=\sqrt2\,\Sigma(\Sigma+I)^{-1}u_s$.
Each mode then has the variance $\frac{(1+\rho)^2}{(2+\rho)^2}+\frac{(1-\rho)^2}{(2-\rho)^2}+\frac12$, which is $1$ for $\rho=0$ and $0.9375$ for $\rho=0.9$: the chain ends short of its target, while by \cref{prop:boundary}(a) a single step from the forward marginal overshoots it.

\paragraph{The identity with the optimal scalar variance (\cref{sec:related}).}
\Citet[Theorem~1]{bao2022analytic} give the optimal scalar variance of a reverse step as
\[
  \sigma_n^{*2}=\lambda_n^2+\Bigl(\sqrt{\bar\beta_n/\alpha_n}-\sqrt{\bar\beta_{n-1}-\lambda_n^2}\Bigr)^{2}
  \Bigl(1-\bar\beta_n\,\tfrac1d\,\E\,\lVert\nabla\log q_n(x_n)\rVert^2\Bigr),
\]
in their notation, where $x_n$ is the state and $q_n$ its marginal.
For the ancestral step of standard diffusion, their symbols read, in ours, $\bar\beta_n=\sigma_t^2$, $\bar\beta_{n-1}=\sigma_s^2$, $\alpha_n=\alpha_{t|s}^2$ and $\lambda_n^2=\sigma^2_{t\to s}$, without a mode index because there is no blur.
Then $\bar\beta_{n-1}-\lambda_n^2=\alpha_{t|s}^2\,\sigma_s^4/\sigma_t^2$, and the first bracket equals $\sigma^2_{t|s}/(\alpha_{t|s}\,\sigma_t)$.
Under Model~G the score of mode $i$ is $-(u_{t,i}-\alpha_t\,m_i)/(\alpha_t^2P_i+\sigma_t^2)$, so the second bracket equals $(\alpha_t^2/\sigma_t^2)\,\frac1d\sum_iW_i(t)$.
The product of the two is $c^2\,\frac1d\sum_iW_i(t)$, where $c=\alpha_s\,\sigma^2_{t|s}/\sigma_t^2$ is the common value of the weights $\cx$ of \cref{eq:posterior}.
Hence $\sigma_n^{*2}$ is the mean over the modes of the variance of the corrected step.



\end{document}